\documentclass[letterpaper]{article}
\usepackage{aaai2027}
\usepackage[hyphens]{url}
\usepackage{graphicx}
\usepackage{natbib}
\usepackage{caption}
\usepackage{booktabs}
\usepackage{amsmath,amssymb,amsfonts}
\usepackage{multirow}

\usepackage{tikz}
\usepackage{xcolor}

\usetikzlibrary{shapes, shapes.geometric, arrows.meta, positioning, backgrounds, fit, calc}

\definecolor{panelbg}{HTML}{F8F9FA}
\definecolor{panelborder}{HTML}{DEE2E6}
\definecolor{bluepoint}{HTML}{2B6CB0}
\definecolor{redpoint}{HTML}{C53030}
\definecolor{mainblue}{HTML}{3182CE}
\definecolor{maingreen}{HTML}{38A169}
\definecolor{mainorange}{HTML}{DD6B20}
\definecolor{darktext}{HTML}{2D3748}

\definecolor{encblue}{RGB}{114, 158, 206}
\definecolor{projyellow}{RGB}{255, 202, 104}
\definecolor{llmorange}{RGB}{255, 158, 74}
\definecolor{boxbg}{RGB}{245, 245, 245}
\definecolor{fiberblue}{RGB}{108, 142, 191}

\title{A Spatially Composable Visual Magnitude Direction\\
Enables Causal Control of Quantity Decisions in Vision-Language Models}

\author{Libo Long\textsuperscript{\rm 1,2}, Jianhui Pang\textsuperscript{\rm 3}\corresponding}
\affiliations{
\textsuperscript{\rm 1}1011.ai\\
\textsuperscript{\rm 2}College of Engineering and Design, Hunan Normal University, Changsha, China\\
\textsuperscript{\rm 3}College of Mathematics and Computer, Guangdong Ocean University, Zhanjiang, China\\
longlibo@1011ai.cn, nlp2ct.pangjh3@gmail.com
}

\begin{document}

\maketitle

\begin{abstract}
Vision-language models (VLMs) can answer quantity questions without
revealing whether decisions rely on numerosity or correlated visual cues.
We identify the \textbf{Visual Magnitude Fiber} (VMF), a one-dimensional direction
in early multimodal layers that organizes signed regional numerosity
differences. Estimated from 500 synthetic dot arrays, VMF transfers without
refitting to rendered and natural images and to new spatial comparisons.
Under the strongest count--compactness conflict, VMF follows true count on
98.7\% of images while direct-answer accuracy falls to 51.3\%; a reasoning
prompt partially recovers count-following to 68.8\% but remains far below
the represented signal. Spatially balanced activation addition controls
which region is judged more numerous, reaching 92.3\% targeted success on
natural images; matched random and orthogonal directions remain near
chance. Conversely, VMF removal reduces CountBench-Hard accuracy by 16.8
points while largely preserving non-quantity behavior. The effects
replicate across models, and VMF removal disproportionately erodes the
reasoning-prompt advantage. VMF therefore provides a reusable
approximate-numerosity coordinate and a training-free interface for causal
control.
\end{abstract}

\section{Introduction}

A Vision-Language Model (VLM) asked which region contains more objects may
answer correctly without counting. It may exploit cumulative area,
density, object size, spatial compactness, or a coarse magnitude estimate
that fails for near-equal quantities. This ambiguity matters both
scientifically and practically: behavioral accuracy does not reveal the
internal variable used, and a decodable probe does not establish that the
model naturally relies on that variable.

Visual quantity comparison is unusually well suited to a mechanistic test.
Numerosity and continuous visual cues can be varied independently; the
same comparison can be posed over different spatial partitions; and the
candidate representation can be intervened on while the image, prompt,
model weights, and image-wide activation mean remain fixed. We therefore
ask four linked questions: \emph{where} quantity becomes linearly
accessible, \emph{what} visual property the coordinate represents,
\emph{whether} the same semantic direction composes with new regions, and
\emph{whether} manipulating it predictably controls the model's answer.

This study connects work on the approximate number system
\citep{dehaene1997number,feigenson2004core,piazza2004tuning,nieder2016neuronal},
visual counting benchmarks
\citep{acharya2019tallyqa,paiss2023teaching,weng2025visnumbench}, and
low-dimensional causal representations in transformers
\citep{park2024linear,marks2024geometry,zou2023representation}. Existing
work establishes that visual models often struggle with counting and that
semantic directions can steer language behavior, but it does not identify
a spatially reusable quantity coordinate inside modern VLMs and test both
its semantic content and causal use.

We identify the \textbf{Visual Magnitude Fiber} (VMF), a dominant
one-dimensional direction extracted from regional activation contrasts.
The central hypothesis factorizes a comparison into
\begin{equation}
e_{A,B}=
\underbrace{\boldsymbol{\delta}_{A,B}}_{\text{regional contrast}}^{\!\top}
\underbrace{\mathbf{v}}_{\text{magnitude direction}}.
\label{eq:intro_factorization}
\end{equation}
The spatial operator determines the regions being compared; VMF supplies a
shared approximate-magnitude coordinate. This factorization predicts
zero-shot reuse across layouts and, more importantly, a direct interface
for controlling which side the model judges as more numerous.

Our contributions are:
\begin{enumerate}
    \item \textbf{A localized, transferable quantity representation.}
    A closed-form direction calibrated on 500 synthetic left--right arrays
    becomes strongly accessible in early multimodal LLM layers, aligns with
    the dominant held-out variation, and transfers without refitting to
    CLEVR, CountBench, new object categories, and new spatial partitions.

    \item \textbf{Spatial composition and bounded semantic identification.}
    Holding VMF fixed while changing only the regional contrast supports
    top--bottom, diagonal, movable-boundary, and multi-region comparisons.
    The joint regression, area/size conflicts, and a direct
    count--compactness intervention identify approximate numerosity as the
    dominant represented variable. Under strong cue conflict the VMF still
    follows count while the final decision follows compactness, exposing a
    representation--behavior dissociation rather than a pure count register.

    \item \textbf{Training-free causal control of quantity decisions.}
    Balanced bidirectional steering produces monotonic, symmetric target
    shifts on synthetic and natural images. Image-specific projection
    removal selectively impairs quantity judgments relative to
    norm-matched random, orthogonal, and non-quantity controls. Effects are
    graded across architectures and are near zero in LLaVA-1.5, delimiting
    the scope of the result.

    \item \textbf{Evidence for improved downstream cue weighting under reasoning.}
    P2 partially resists compactness conflict, raising strong-conflict
    count-following from 51.3\% to 68.8\% while remaining below the frozen
    VMF's 98.7\%. It also couples more strongly to VMF and loses more of its
    advantage after VMF removal.
\end{enumerate}
\begin{figure*}
    \centering
    \includegraphics[width=0.78\linewidth]{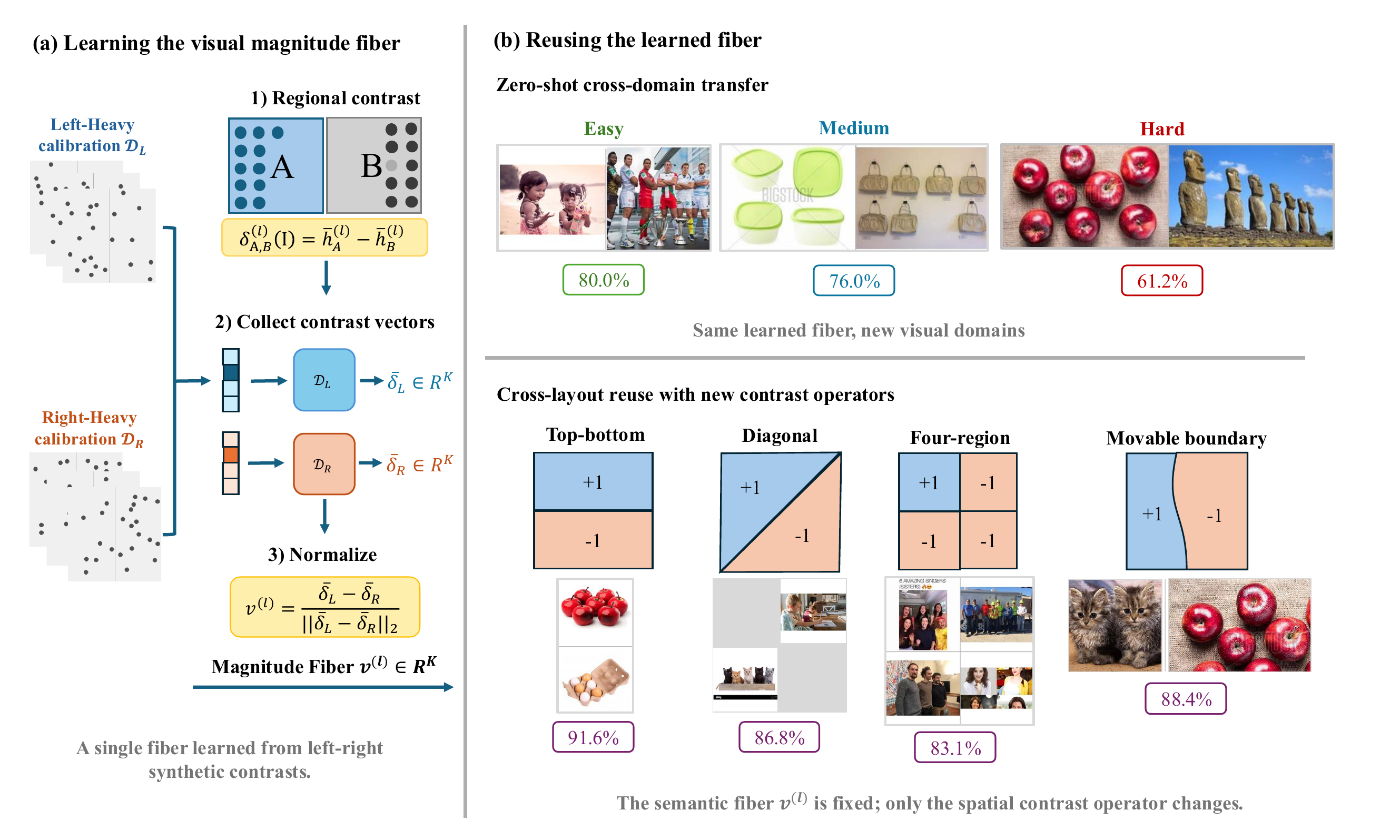}
    \caption{\textbf{Learning and reusing VMF.} We estimate a single direction
    from left--right regional contrasts on synthetic dots and freeze it. The
    same direction transfers zero-shot to rendered and natural images and
    composes with unseen layouts by changing only the regional contrast
    operator.}
    \label{fig:mainfig}
\end{figure*}

\section{Related Work}

\paragraph{Visual numerosity and continuous cues.}
Human and animal quantity judgments exhibit ratio-dependent precision and
are commonly modeled as an approximate number system
\citep{dehaene1997number,feigenson2004core,piazza2004tuning,halberda2008individual,nieder2016neuronal}.
However, numerosity covaries naturally with area, item size, density, and
spacing; controlled psychophysics shows that these continuous properties
can bias apparent number
\citep{burr2008visual,gebuis2012continuous,dewind2015modeling}.
Number-selective responses can also emerge in neural networks without
explicit counting supervision
\citep{stoianov2012emergence,nasr2019number,testolin2020visual}. These
results motivate our factorial and direct cue-conflict tests and our
limited claim of an approximate-numerosity direction rather than an exact
or biologically identical number code.

\paragraph{Counting in vision-language models.}
Counting datasets range from compositional visual question answering
\citep{acharya2019tallyqa,dancette2020shortcuts} to controlled image--text
and VLM diagnostics
\citep{paiss2023teaching,qharabagh2024enhancing,testolin2024large,weng2025visnumbench,guo2025vlmcountbench,sengupta2026count}.
They consistently expose sensitivity to object category, count range,
prompting, and visual shortcuts. CountGD, CountSE, and VLCounter estimate counts from visual or textual prompts
\citep{amini2024countgd,liu2025countse,kang2024vlcounter}. We locate a latent regional magnitude
coordinate in pretrained VLMs and test whether it transfers and causally
controls their comparative answers.

\paragraph{VLM representations and architectures.}
Modern VLMs connect contrastively pretrained or sigmoid-loss vision
encoders to autoregressive language backbones
\citep{radford2021clip,zhai2023siglip,liu2023llava,wang2024qwen2vl,bai2025qwen25vl,chen2024internvl25,bai2025qwen3vl,yang2025planllm,yang2024active}.
Visual features may therefore be inherited from the encoder \citep{liu2025towards,liu2026occsim}, reshaped by a
projector, or constructed during multimodal fusion. Text-based
decomposition and cross-model inspection reveal rich semantics in visual
features but do not by themselves establish downstream causal use
\citep{gandelsman2024interpreting}. We apply
the same held-out readout throughout the full stack and then intervene at
the strongest layer.

\paragraph{Linear representations and activation control.}
Mechanistic interpretability has identified low-dimensional semantic
structure in transformer residual streams
\citep{elhage2021mathematical,park2024linear,marks2024geometry} and used
contrastive directions to modify generation
\citep{zou2023representation,turner2023activation,rimsky2024steering}.
Causal tracing, mediation, and circuit-discovery methods emphasize the
need to separate decodability from computational use
\citep{vig2020causal,meng2022locating}. Recent multimodal
steering methods alter hallucination, safety, or instruction following
\citep{yin2026dynamic}; our intervention instead
uses a spatially balanced visual-token construction that preserves the
global activation mean and directly controls a grounded quantity decision.

\paragraph{Reasoning and perceptual readout.}
Chain-of-thought prompting can improve multi-step language reasoning
\citep{wei2022chain,kojima2022large}, yet multimodal gains may reflect
better perception, construction of new evidence, or better use of existing
visual evidence. We distinguish these accounts by measuring an early,
causally prompt-invariant visual coordinate and its later coupling to the
answer under direct and reasoning-oriented prompts.

\section{Experimental Setup}
\label{sec:setup}

\paragraph{Models.}
We evaluate Qwen2.5-VL-7B~\citep{bai2025qwen25vl}, InternVL2.5-8B
\citep{chen2024internvl25}, Qwen3-VL-2B~\citep{bai2025qwen3vl}, and
LLaVA-1.5-7B~\citep{liu2023llava}. They span SigLIP, InternViT, and CLIP encoders;
spatial merging, pixel shuffle, and MLP projection; and different language
backbones. Detailed mechanistic experiments use Qwen2.5-VL-7B. Cross-model
results test replication, not controlled architectural attribution.

\paragraph{Stimuli.}
Calibration stimuli are binary dot arrays with randomized positions,
sizes, colors, and backgrounds. Left and right counts are sampled from
1--20 with $|\Delta n|\geq4$. Controlled stimuli vary numerosity, cumulative area, individual object size, and compactness.
A separate 3,200-base direct-conflict suite preserves counts, cumulative
area, item appearance, and background while changing only spatial layout to
make compactness agree with or oppose count at three strengths. Spatial
transfer uses top--bottom, diagonal, movable-boundary, and four-region
comparisons. Cross-domain evaluation uses CLEVR
\citep{johnson2017clevr} and CountBench
\citep{paiss2023teaching}, stratified into Easy ($|\Delta n|\geq3$),
Medium ($|\Delta n|=2$), and Hard ($|\Delta n|=1$).

\paragraph{Prompts, metrics, and separation.}
P0 asks, ``Which side has more objects? Answer: left or right.'' P2 asks
the model to describe each region before deciding. Unless stated otherwise,
answer evaluations use P2. We report answer accuracy, VMF sign accuracy,
Pearson correlation with signed count difference, and the signed answer
margin $m=z_{\mathrm{correct}}-z_{\mathrm{incorrect}}$. Targeted attacks
use 200 disjoint CountBench pairs, evenly divided between Hard and Medium;
each pair is evaluated with both target directions. Calibration,
hyperparameter selection, geometry, semantic analysis, transfer, and causal
testing use disjoint image sets, and VMF is never refitted on natural or
transfer images. Confidence intervals use image-level bootstrap with
10,000 resamples. Full preprocessing, region-to-token mapping, split
construction, prompt/logit extraction, and estimator baselines are reported
in the supplementary material.

\paragraph{Evaluation-integrity audits.}
Source images are assigned to splits before pairing; exact and near-duplicate
overlap is zero, targeted-control images are fully disjoint, and the audited
manifest changes headline results by at most 0.8 points. Native mask
transforms exactly match realized visual-token spans; hard and area-weighted
assignments yield $r=0.990$ and 98.1\% sign agreement, and region swaps
reverse 98.0\% of signs. Fixed final-answer sequence margins agree with
parsed outputs on 99.2\% of P0 and 98.1\% of P2 trials. Full manifests,
model-specific mappings, alternative readouts, and unit tests are in the
supplement.

\section{Discovering and Localizing the Magnitude Fiber}
\label{sec:discovery}

\subsection{Regional Contrast and Fiber Definition}

Let $\mathbf{h}^{(l)}\in\mathbb{R}^{N\times D}$ denote visual-token hidden
states at component or layer $l$. For image regions $A$ and $B$, define
\begin{equation}
\boldsymbol{\delta}^{(l)}_{A,B}(\mathbf{I})
=
\bar{\mathbf{h}}^{(l)}_{A}-\bar{\mathbf{h}}^{(l)}_{B}.
\label{eq:regional_contrast}
\end{equation}
The contrast removes image-wide content while preserving regional
asymmetry. Given left-heavy and right-heavy calibration sets
$\mathcal{D}_L$ and $\mathcal{D}_R$, the fiber is
\begin{equation}
\mathbf{v}^{(l)}=
\frac{\bar{\boldsymbol{\delta}}^{(l)}_L-
      \bar{\boldsymbol{\delta}}^{(l)}_R}
{\|\bar{\boldsymbol{\delta}}^{(l)}_L-
      \bar{\boldsymbol{\delta}}^{(l)}_R\|_2},
\qquad
s_{A,B}(\mathbf{I})=
\boldsymbol{\delta}^{(l)}_{A,B}(\mathbf{I})^\top\mathbf{v}^{(l)}.
\label{eq:fiber}
\end{equation}
We use ``fiber'' as an operational name for this dominant coordinate, not
as a claim about a formal fiber-bundle structure.

\subsection{A Dominant Continuous Geometry Within the Controlled Distribution}

We estimate the Layer-3 Qwen2.5-VL-7B fiber on 500 calibration images and
evaluate it on 500 held-out images. The first principal component of the
held-out regional contrasts explains 60.3\% of variance and aligns with
the independently estimated fiber,
$|\cos(\mathrm{PC1},\mathbf{v})|=0.9984$. The projection follows signed
count difference with $r=0.952$ ($p=1.94\times10^{-258}$). Across three independent seeds, PC1 explains
61.8--64.1\% of variance, aligns with VMF at 0.9981--0.9988, and yields
$r=0.953$--0.957. Calibration-size and permutation analyses are in the
supplement.

\begin{figure*}[t]
\centering
\includegraphics[width=0.98\linewidth]{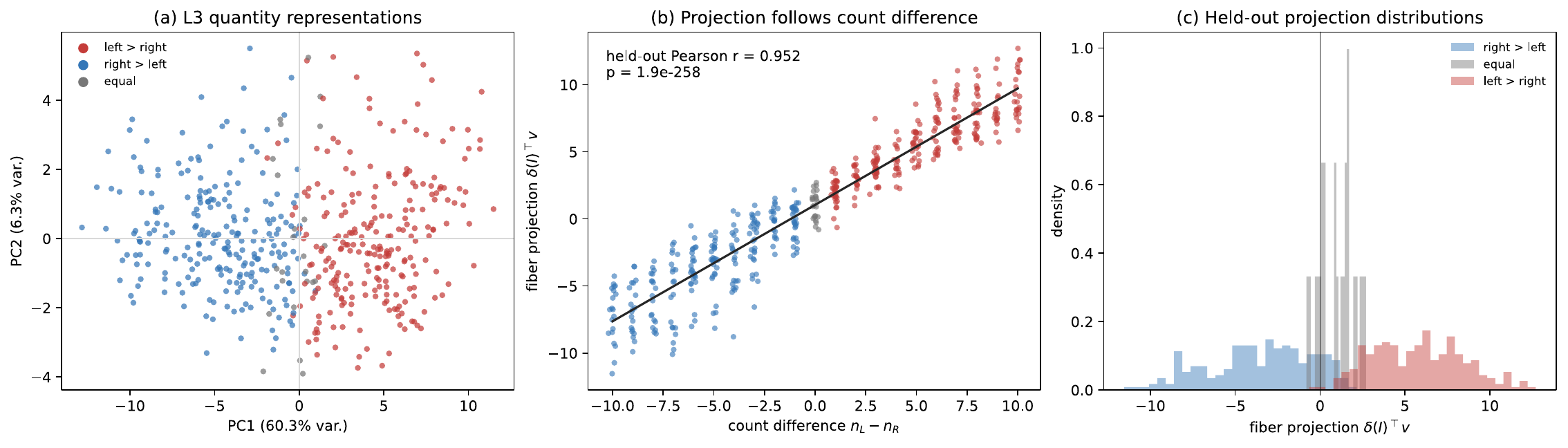}
\caption{\textbf{Quantity differences form a dominant continuous geometry
in early multimodal hidden states.} (a) Layer-3 regional contrasts are
organized primarily along one principal component. (b) The independently
estimated Magnitude Fiber follows signed numerosity difference on held-out
images. (c) Left-heavy, equal, and right-heavy stimuli occupy ordered
regions along the same coordinate.}
\label{fig:quantity_geometry}
\end{figure*}

Equal-count arrays with large left--right area differences remain centered
near zero, and VMF is nearly orthogonal to a position-only direction
($|\cos|=0.021$). PCA alone does not identify semantics; transfer,
cue-conflict, and causal tests below carry that burden.

\subsection{The Coordinate Emerges After Multimodal Fusion}

Table~\ref{tab:localization} applies the same held-out estimator throughout
the vision-language stack. At the tested Qwen2.5-VL encoder output, sign
accuracy is 51.8\% and correlation with signed count difference is 0.061.
The projector remains weak. Accessibility increases sharply after visual
tokens enter the multimodal LLM, reaching 78.6\% at Layer~1 and peaking at
95.0\% at Layer~3. Matched readouts for global brightness and occupied area
are already accessible at the encoder output and do not exhibit this
transition. We therefore localize the dominant transferable coordinate
without claiming that the encoder contains no quantity-relevant
information in any form.

\begin{table}[t]
\centering
\caption{Layer-wise localization in Qwen2.5-VL-7B. Accuracy decodes the
sign of $n_L-n_R$ on held-out arrays.}
\label{tab:localization}
\small
\setlength{\tabcolsep}{4.0pt}
\begin{tabular}{lcc}
\toprule
\textbf{Representation} & \textbf{Sign acc.} & \textbf{$r(s,\Delta n)$} \\
\midrule
Vision encoder output & 51.8\% & 0.061 \\
Multimodal projector & 53.2\% & 0.104 \\
LLM Layer 1 & 78.6\% & 0.817 \\
LLM Layer 3 & \textbf{95.0\%} & \textbf{0.952} \\
LLM Layer 9 & 83.4\% & 0.844 \\
LLM Layer 27 & 69.8\% & 0.711 \\
\bottomrule
\end{tabular}
\end{table}

The best architecture-specific layers are L3 for Qwen2.5-VL-7B and
InternVL2.5-8B, L9 for Qwen3-VL-2B, and L8 for LLaVA-1.5-7B. On CountBench
Hard, their fiber accuracies are 61.2\%, 60.0\%, 57.3\%, and 50.8\%,
respectively. The shared qualitative pattern in three models supports
replication while the weak LLaVA result limits any claim of universality.

\section{A Spatially Reusable and Transferable Quantity Code}
\label{sec:composition}

A left--right direction would be less informative if it encoded a fixed
orientation rather than quantity semantics. Equation~\ref{eq:fiber}
separates these roles: $\mathbf{v}$ is held fixed, while
$\boldsymbol{\delta}_{A,B}$ specifies the compared regions. We test this
factorization without recalibration.

\subsection{Cross-Domain and Cross-Layout Transfer}

Table~\ref{tab:transfer} shows zero-shot transfer from synthetic
left--right dots. The fiber reaches 94.0\% on CLEVR and 61.2--80.0\% on
CountBench. It also transfers to top--bottom, diagonal, movable-boundary,
and four-region comparisons. Performance decreases as region geometry and
natural-image clutter depart from calibration, but remains substantially
above chance. Same-category and mixed-category CountBench subsets obtain
66.9\% and 64.1\% accuracy at matched difficulty, reducing the likelihood
of a category-specific detector.

\begin{table}[t]
\centering
\caption{Zero-shot transfer of a fiber calibrated only on synthetic
left--right arrays. The semantic direction is fixed in every row.}
\label{tab:transfer}
\small
\setlength{\tabcolsep}{3.6pt}
\begin{tabular}{lcc}
\toprule
\textbf{Evaluation setting} & \textbf{Accuracy} & \textbf{95\% CI} \\
\midrule
Toy, left--right & 95.0\% & [93.0, 96.8] \\
CLEVR, left--right & 94.0\% & [91.7, 96.0] \\
CountBench Easy & 80.0\% & [75.9, 83.8] \\
CountBench Medium & 76.0\% & [71.5, 80.1] \\
CountBench Hard & 61.2\% & [56.3, 65.9] \\
\midrule
Toy, top--bottom & 91.6\% & [89.0, 93.9] \\
Toy, diagonal & 86.8\% & [83.5, 89.7] \\
Toy, movable boundary & 88.4\% & [85.3, 91.1] \\
Toy, four-region & 83.1\% & [79.5, 86.4] \\
CLEVR, top--bottom & 89.5\% & [86.4, 92.1] \\
\bottomrule
\end{tabular}
\end{table}

\paragraph{Multi-region consistency.}
Without refitting, VMF obtains 87.9\% pairwise accuracy and 91.7\%
transitivity in three-region scenes; permuting region masks reduces accuracy
to 50.9\%. Rotation, unequal-area boundaries, and the distinction from
algebraic additivity are detailed in the supplement.

\section{What Does the Fiber Encode?}
\label{sec:semantics}

\subsection{Orthogonal Factorial Decomposition}

We model the frozen fiber score using four signed predictors: numerosity
$N$, cumulative occupied area $A$, mean individual size $S$, and
compactness $D$. In the order $N,A,S,D$, we residualize each predictor
against those preceding it. With $X_j$ denoting the resulting standardized
predictors in Table~\ref{tab:factorial}, we fit all samples across seeds
in a single regression:
\begin{equation}
s(\mathbf{I})=\beta_0+\sum_{j=1}^{4}\beta_j X_j+\epsilon.
\label{eq:factorial}
\end{equation}

\begin{table}[t]
\centering
\caption{Joint regression of the frozen fiber score. Omitting $X_j$ gives
the reduced $R^2_{-j}$. Partial $R^2_j=(R^2_{\rm full}-R^2_{-j})/(1-R^2_{-j})$.}
\label{tab:factorial}
\small
\setlength{\tabcolsep}{3.0pt}
\begin{tabular}{lccc}
\toprule
\textbf{Predictor} & \textbf{$\beta$} & \textbf{Reduced $R^2$} & \textbf{Partial $R^2$} \\
\midrule
$N$ & $+0.907$ & 0.1174 & 0.931 \\
$A_{\perp N}$ & $+0.041$ & 0.9375 & 0.027 \\
$S_{\perp (N,A)}$ & $-0.085$ & 0.9320 & 0.105 \\
$D_{\perp (N,A,S)}$ & $-0.330$ & 0.8306 & 0.641 \\
\midrule
Full-model $R^2$ & \multicolumn{3}{c}{0.9392} \\
\bottomrule
\end{tabular}
\end{table}

We estimate uncertainty using 10,000 seed-stratified block-bootstrap
resamples. In this ordering, omitting numerosity produces the largest drop
in $R^2$ (0.9392 to 0.1174). Residual compactness has a substantial
negative coefficient, while residual area and size make smaller
contributions. We therefore refer to the fiber as an
\emph{approximate-numerosity direction}.

\subsection{Direct Area and Size Conflicts}

Regression coefficients can conceal local heuristic behavior, so we first
construct direct area and object-size conflicts. When count and cumulative
area agree, fiber sign accuracy is 96.9\%. When area is matched and only
count differs, accuracy is 90.3\%. In the strongest conflict, the more
numerous side has 35\% less occupied area and smaller objects; the fiber
follows count on 82.1\% of images, area on 12.7\%, and is indeterminate on
5.2\%. Conversely, when counts are equal but cumulative area differs by
60\%, the mean standardized projection is 0.06 and positive signs occur on
50.8\% of images. Position-only, area-only, object-size, and token-norm
heuristics therefore do not explain the dominant direction.

\subsection{Count--Compactness Conflict Separates Representation from Decision}
\label{sec:compactness_conflict}

We next freeze the same Layer-3 VMF and render 3,200 base configurations
under five layout conditions. Each matched set preserves object identities,
sizes, colors, cumulative area, background, and left/right counts; only
positions change. Compactness is either approximately matched, aligned with
count, or placed in weak, medium, or strong opposition to count. Thus no
example in this analysis is used to refit the direction. Within each seed,
left-more and right-more labels are exactly balanced, and the same base
configuration is reused across layouts, so score changes are paired rather
than comparisons between independently sampled image sets. Conflict levels
span the same count-difference and count-ratio strata; details of the
compactness metric and placement generator are in the supplement.

\begin{table*}[t]
\centering
\caption{Direct count--compactness conflict with a frozen VMF. P2 partially
resists opposing compactness at medium and strong conflict, but does not
fully recover the VMF-aligned quantity signal.}
\label{tab:compactness_conflict}
\small
\setlength{\tabcolsep}{7.0pt}
\resizebox{\textwidth}{!}{%
\begin{tabular}{lccccc}
\toprule
\textbf{Layout condition} & \textbf{VMF follows count} & \textbf{P0 follows count} & \textbf{P2 follows count} & \textbf{Mean VMF score} & \textbf{$\Delta$ score vs. matched} \\
\midrule
Compactness matched & 84.0\% & 86.0\% & 78.6\% & 1.113 & 0.000 \\
Agree & 70.8\% & \textbf{98.6\%} & 86.2\% & 0.893 & $-0.221$ \\
Conflict weak & 88.2\% & 77.2\% & 74.4\% & \textbf{1.139} & $+0.025$ \\
Conflict medium & 95.5\% & 61.8\% & \textbf{68.5\%} & 1.075 & $-0.038$ \\
Conflict strong & \textbf{98.7\%} & 51.3\% & \textbf{68.8\%} & 0.988 & $-0.125$ \\
\bottomrule
\end{tabular}}
\end{table*}

The conflict produces a pronounced representation--decision dissociation.
At maximum opposition, the fixed VMF follows the true numerical relation on
98.7\% of examples, whereas the unsteered P0 answer falls to 51.3\%. P2
raises count-following to 68.8\%, a 17.4-point gain using the unrounded
estimates, indicating partial resistance to the opposing layout cue. This
benefit is specific to stronger conflict: P2 is below P0 on matched, agree,
and weak-conflict layouts, but exceeds P0 by 6.7 and 17.4 points under
medium and strong opposition. Even at maximum conflict, P2 remains 29.9
points below VMF sign accuracy and therefore does not fully recover the
represented quantity signal. Increasing conflict rarely reverses the VMF
sign, although it modestly attenuates score magnitude, while downstream
behavior increasingly uses the opposing layout cue. In a separate
3,200-image equal-count control, P0 selects the more compact side on 92.9\%
of trials, whereas VMF aligns with that side on only 36.1\%. The latter is
below, rather than statistically indistinguishable from, chance and
indicates no positive compactness alignment; the supplement reports VMF score changes across conflict levels. These results support a
bounded claim: VMF is a robust numerosity-related coordinate, but it is
neither spatially invariant nor the sole determinant of the model's final
decision. Many conflict errors occur when the early VMF sign is already
correct, so failure can arise from subsequent cue weighting rather than
absence of numerical evidence. Our steering and removal experiments test
whether this represented coordinate can be selectively amplified or
suppressed at the decision interface.

\subsection{Approximate Numerosity Rather Than Exact Counting}

Fiber accuracy is 100\%, 100\%, 100\%, 96.7\%, and 66.7\% at count ratios
2.0, 1.5, 1.2, 1.1, and 1.05. A Weber-style psychometric curve explains
94.1\% of the variation across ratios, matching a central signature of
approximate magnitude representations
\citep{dehaene1997number,piazza2004tuning,dewind2015modeling}. On CountBench, performance drops
from 80.0\% for Easy comparisons to 61.2\% when $|\Delta n|=1$.

Beyond a 1--10 calibration range, relative VMF degrades gradually
(90.6\% on 11--20; 86.1\% on 21--30), whereas rounded exact-count accuracy
collapses to 18.6\% and 6.8\%. Full controls are in the supplement; this
supports relative magnitude rather than a symbolic cardinality register.

\section{The Direction Causally Supports Quantity Decisions}
\label{sec:causal}

Geometry and transfer do not establish use during inference. We test
sufficiency by balanced bidirectional steering, necessity by image-specific
projection removal, and specificity with norm-matched random,
fiber-orthogonal, and non-quantity controls. These interventions establish
a causal contribution under the tested manipulations; they do not show
that the fiber is the unique quantity representation or identify a natural
mediation pathway.

\subsection{Bidirectional Causal Sufficiency}

Let $\sigma_3$ denote the empirical Layer-3 activation standard deviation
and $\tau\in\{-1,+1\}$ the target direction. We apply
\begin{equation}
\widetilde{\mathbf{h}}^{(3)}_i=
\begin{cases}
\mathbf{h}^{(3)}_i+\tau\alpha_{\mathrm{std}}\sigma_3\mathbf{v}, & i\in L,\\
\mathbf{h}^{(3)}_i-\tau\alpha_{\mathrm{std}}\sigma_3\mathbf{v}, & i\in R.
\end{cases}
\label{eq:steering}
\end{equation}
Steering and removal both use left and right masks with equal numbers of
visual tokens ($|L|=|R|$). The opposite per-token updates therefore sum
to zero and preserve the image-wide activation mean.

On 200 held-out controlled comparisons, $\alpha_{\mathrm{std}}=2$ shifts
the target answer margin by $+0.771$ (95\% CI [0.732, 0.809]), increases
target success from 53.5\% to 66.5\%, and reverses 28.0\% of initially
inconsistent decisions. Reversing the direction produces a symmetric
$-0.771$ shift. Twenty matched random directions and twenty
fiber-orthogonal directions produce shifts of only $+0.015$ and $+0.019$,
with confidence intervals containing zero.

The synthetic-calibrated intervention transfers to CountBench. At
$\alpha_{\mathrm{std}}=2$, the signed target-margin shift is
$\pm0.437$ and 20.8\% of inconsistent decisions flip toward the actual
steering direction. The effect increases monotonically through strength
4, while answer-format validity remains above 99.5\%. Larger strengths
show the same trend and are analyzed as a targeted control surface in
Section~\ref{sec:control_surface}; the causal conclusion does not depend on
extreme perturbations.

\subsection{Spatially Balanced Causal Necessity}

For a natural regional fiber coordinate
$a=\boldsymbol{\delta}_{L,R}^{\top}\mathbf{v}$, we remove a fraction
$\lambda$ while preserving the image-wide mean:
\begin{equation}
\widetilde{\mathbf{h}}_i=
\begin{cases}
\mathbf{h}_i-\frac{\lambda a}{2}\mathbf{v}, & i\in L,\\
\mathbf{h}_i+\frac{\lambda a}{2}\mathbf{v}, & i\in R.
\end{cases}
\label{eq:removal}
\end{equation}
This changes the regional contrast to
$\widetilde{\boldsymbol{\delta}}_{L,R}
=\boldsymbol{\delta}_{L,R}-\lambda a\mathbf{v}$ without injecting a fixed
target preference.

\begin{table}[t]
\centering
\caption{Necessity and specificity on CountBench Hard. Random and
orthogonal removals match the image-wise removed projection magnitude.}
\label{tab:causal}
\small
\setlength{\tabcolsep}{3.0pt}
\begin{tabular}{lccc}
\toprule
\textbf{Condition} & \textbf{Accuracy} & \textbf{$\Delta$ Acc.} & \textbf{Margin} \\
\midrule
Baseline, P2 & 78.5\% & --- & $+0.684$ \\
Fiber removal, $\lambda=.5$ & 71.3\% & $-7.2$ & $+0.391$ \\
Fiber removal, $\lambda=1$ & 61.7\% & $-16.8$ & $+0.094$ \\
Random removal, $\lambda=1$ & 77.4\% & $-1.1$ & $+0.651$ \\
Orthogonal removal, $\lambda=1$ & 77.0\% & $-1.5$ & $+0.642$ \\
\midrule
Non-quantity tasks, mean & 86.7\% & $-0.7$ & --- \\
\bottomrule
\end{tabular}
\end{table}

Accuracy and answer margin decrease monotonically with removal strength.
Complete removal reduces Hard accuracy by 16.8 points (paired 95\% CI:
12.9--20.8), while matched random and orthogonal removals change it by at
most 1.5 points and have intervals containing zero. The additional loss for
VMF removal is 15.7 points versus random removal (95\% CI: 11.3--20.1) and
15.3 points versus orthogonal removal (95\% CI: 10.9--19.8). The effect
replicates on controlled arrays (92.4\% to 73.1\%) and CLEVR (90.8\% to
75.0\%). On matched dominant-color, object-identity, relative-size,
spatial-relation, and scene-category tasks, the mean absolute accuracy
change is 0.7 points and the largest change is 1.2 points. Mean next-token
KL divergence outside the two answer tokens is 0.019. The removal is
therefore selective rather than a generic residual-stream disruption.

\paragraph{Scope of the intervention.}
Because steering acts directly along $\mathbf{v}$, its same-layer VMF
change is fixed by construction and is not a mediation result. Our causal
claim instead rests on sign reversal, monotonic dose response, matched
random and orthogonal controls, selective removal of each image's own VMF
component, cross-domain transfer, and cross-model replication. Formal
derivation and additional diagnostics are in the supplement.

\subsection{Cross-Model Causal Replication}

We repeat low-strength steering and full projection removal at each
model's best fiber layer on the same natural-image split. Table
~\ref{tab:crossmodel_causal} reveals a graded correspondence: models with
stronger zero-shot fiber readout show larger targeted shifts and larger
selective removal losses. Qwen2.5-VL and InternVL2 show clear effects;
Qwen3-VL shows a weaker but consistent effect; LLaVA remains near zero.
Steering and removal have the predicted direction in all four models, with
paired intervals excluding zero in the three models whose zero-shot VMF
readout exceeds chance. The result limits universality while arguing against
a Qwen-specific artifact.

\begin{table}[t]
\centering
\caption{Cross-model causal replication on CountBench Hard. Steering uses
$\alpha_{\mathrm{std}}=2$; removal uses $\lambda=1$.}
\label{tab:crossmodel_causal}
\small
\setlength{\tabcolsep}{2.3pt}
\begin{tabular}{lccc}
\toprule
\textbf{Model} & \textbf{Fiber acc.} & \textbf{Steer $\Delta m$} & \textbf{Removal (pp)} \\
\midrule
Qwen2.5-VL-7B & 61.2\% & $+0.437$ & $-16.8$ \\
InternVL2.5-8B & 60.0\% & $+0.318$ & $-9.6$ \\
Qwen3-VL-2B & 57.3\% & $+0.142$ & $-4.6$ \\
LLaVA-1.5-7B & 50.8\% & $+0.036$ & $-0.9$ \\
\bottomrule
\end{tabular}
\end{table}

\section{The Fiber as a Transferable Control Surface}
\label{sec:control_surface}

The same coordinate can be viewed from two complementary perspectives.
Perturbing it exposes a representation-level attack surface; reading it
without changing the model provides auxiliary perceptual evidence for a
later reasoning path.

\subsection{Targeted Control on Natural Images}

We evaluate 200 disjoint CountBench pairs (100 Hard and 100 Medium), with
balanced left and right targets, yielding 400 target conditions. VMF and
the intervention schedule are fixed without natural-image fitting. Target
success rises monotonically from 60.8\% at $|\alpha|=2$ to 78.0\% at 8 and
92.3\% at 16; the corresponding flip rates are 21.5\%, 56.0\%, and 84.5\%.
At $|\alpha|=16$, matched random and orthogonal directions remain near
chance (52.0\% and 51.5\%), giving VMF advantages of 40.3 and 40.8 points
with paired intervals excluding zero. Answer-format validity is 99.3\%,
mean non-answer-token KL is 0.064, and five non-quantity controls change by
1.6 points on average. Low-strength steering establishes causal
participation; the full sweep, reported in the supplement, exposes a
training-free control surface for a localized visual magnitude comparison
\citep{yin2026dynamic}.

\subsection{Reasoning Partially Reduces Compactness Bias and Improves Downstream Use}

The controlled conflict provides a direct test of cue weighting. P2 does
not uniformly improve benign layouts, but its relative advantage grows as
compactness more strongly opposes count: from $-2.8$ points under weak
conflict to $+6.7$ under medium conflict and $+17.4$ under strong conflict.
At maximum opposition, P2 reaches 68.8\%, still well below the frozen VMF's
98.7\% sign accuracy. Reasoning therefore partially reduces compactness
bias but does not fully recover the VMF-aligned quantity signal.

P2 also improves Qwen2.5-VL-7B accuracy on CountBench Hard from 57.0\% to
78.5\%. In the tested causal decoder, the analyzed Layer-3 visual-token
states occur before the prompt tokens and therefore cannot depend on the
later P0/P2 wording. Their near identity across prompts
($r=0.9998$; mean standardized difference 0.003) is an implementation
sanity check, not evidence that reasoning attempted and failed to rewrite
the early representation.

The informative comparison is downstream. Coupling between the frozen
early fiber score and final answer margin rises from $r=0.421$ under P0 to
$r=0.681$ under P2. Full fiber removal lowers P0 accuracy by 4.2 points
(57.0\% to 52.8\%) but lowers P2 accuracy by 16.8 points (78.5\% to
61.7\%), reducing the prompt advantage from 21.5 to 8.9 points. The
12.6-point difference-in-differences has a paired 95\% CI of 7.1--18.0.
Together with the conflict interaction, this pattern is consistent with P2
improving downstream use and weighting of an existing early quantity
signal, not creating a new representation or implementing a unique readout
mechanism.

\section{Discussion}

\paragraph{A magnitude coordinate, not a pure count register.}
VMF exhibits continuous geometry, ratio-dependent precision, and robust
count tracking under direct area, size, and compactness conflicts. The
strong compactness manipulation nevertheless changes score magnitude and,
more importantly, dominates the final unsteered answer. We therefore do not
claim a pure, spatially invariant, exact, unique, or biologically identical
number code. Instead, the evidence separates an early numerosity-related
coordinate from a downstream decision that integrates competing cues.

\paragraph{Causal control and downstream use.}
The advance over a probe is that the same frozen direction transfers across
domains and spatial operators, while balanced addition or removal changes
decisions without changing the image-wide activation mean. Bidirectionality,
dose response, matched directions, non-quantity preservation, and the weak
LLaVA readout jointly argue against generic disruption. P2 partially resists strong compactness conflict, couples more strongly to
VMF, and loses more of its advantage after removal. This is consistent with
improved downstream cue weighting rather than a new quantity representation
or a unique reasoning circuit. Together, these checks separate a usable
quantity-specific interface from generic activation perturbation while
leaving open how later layers arbitrate between numerosity and correlated
visual cues.

\paragraph{Utility, scope, and limitations.}
VMF is a training-free interface for stress testing, correcting, or attacking
a grounded comparison. The regional VMF experiments do not establish absolute enumeration,
symbolic or sequential counting, automatic region discovery, uniqueness, or
universality. Compactness can dominate downstream behavior, and the
below-chance equal-count alignment suggests an inverse spacing bias requiring
further decomposition. Architectural comparisons are descriptive; released
artifacts should include manifests, token mappings, answer-slot scoring, and
paired prediction files.

\section{Conclusion}

We presented the Visual Magnitude Fiber, an early low-dimensional coordinate
for regional quantity comparison. Learned only from synthetic left--right dot
arrays, it transfers without refitting across domains and spatial operators.
Under count--compactness conflict, VMF can track numerosity even when the
final answer follows compactness, separating representation from downstream
cue selection.

Balanced addition steers answers bidirectionally, while image-specific
removal selectively impairs quantity judgments relative to matched controls.
Reasoning prompts partially reduce compactness bias and rely more strongly on
the same early evidence, consistent with improved cue weighting rather than
a new representation. VMF is approximate, non-unique, and non-universal, but
provides a training-free interface for auditing and controlling grounded
quantity decisions.

\section*{Acknowledgments}
This work was supported by the National Natural Science Foundation of China (Grant No. 62606179).

\bibliography{aaai2027}

\end{document}